\documentclass[11pt]{article}
\pdfoutput=1

\usepackage[preprint]{acl}
\usepackage{times}
\usepackage{latexsym}
\usepackage[T1]{fontenc}
\usepackage[utf8]{inputenc}
\usepackage{microtype}
\usepackage{amsmath,amssymb,amsthm}
\usepackage{booktabs}

\newtheorem{theorem}{Theorem}
\newtheorem{proposition}{Proposition}
\newtheorem{corollary}{Corollary}

\newcommand{\types}{[N]}
\newcommand{\Y}{\mathcal{Y}}
\newcommand{\A}{\mathcal{A}}
\newcommand{\U}{\mathcal{U}}
\newcommand{\Sset}{\mathcal{S}}
\newcommand{\Outside}{\mathsf{outside}}
\newcommand{\Begin}{\mathsf{begin}}
\newcommand{\Continue}{\mathsf{continue}}
\newcommand{\stateO}{\mathsf{O}}

\title{How Many Tags Does Flat NER Need?\\
Minimum Alphabets, Capacity, and Redundancy}

\author{Yingjia Cai}
\date{}

\begin{document}
\maketitle

\begin{abstract}
Sequence labeling for flat named entity recognition (NER) uses tag sets of several sizes: with $N$ entity types, IO has $N+1$ tags, BIO $2N+1$, BIOES $4N+1$, and other schemes fall in between.
We ask which of these sizes the task actually requires, and what the extra tags provide.
First, $N+2$ tags are the minimum for encoding every flat annotation without loss: IO fails only because it cannot separate two adjacent entities of the same type, and a single extra tag fixes this.
Counting annotations exactly shows that this minimum stays nearly tight even if tags need not be assigned one per token.
Second, we introduce \emph{Untyped-I BIO}, which keeps BIO's typed begin tags but replaces its $N$ continuation tags with a single untyped $I$ ($N+2$ tags); it attains the minimum, and it is the only scheme of that size in which every left-to-right decoding action has a fixed tag. Requiring instead that every tag be readable without context yields BIO, and adding one token of lookahead to each yields simplified BILOU and BIOES.
Finally, because all of these schemes have the same number of valid tag sequences, their extra tags can be compared directly as redundancy: about one bit per token for BIO and simplified BILOU and two for BIOES; this redundancy is what tag-bigram constraints exploit to catch invalid sequences.
\end{abstract}

\section{Introduction}
\label{sec:intro}

Flat named entity recognition (NER) identifies contiguous, non-overlapping spans in a tokenized sentence and assigns each span one of $N \ge 1$ entity types.
In sequence labeling, each token receives one tag from a finite alphabet $\Sigma$, and a decoder maps the tag sequence back to typed spans \citep{ramshaw-marcus-1995-text,tjong-kim-sang-de-meulder-2003-introduction,lample-etal-2016-neural}.
Across the NER and chunking literature, tag inventories come in sizes $N+1$ (IO), $2N+1$ (BIO), $2N+3$ (simplified BILOU), $3N+1$ (BIA), and $4N+1$ (BIOES/BILOU) (Section~\ref{sec:related}).

As a running example, take $N=2$ entity types, person ($P$) and organization ($R$), and the seven-token annotation
\begin{equation}
  \mbox{\small$[\text{Alice Smith}]_P\,[\text{Bob}]_P\,[\text{New York Times}]_R\,\text{said}$}
  \label{eq:running-example}
\end{equation}
Here \emph{Smith} continues a person span, whereas \emph{Bob} immediately starts a second person span.
Plain IO ($N+1 = 3$ tags) outputs $(T_P, T_P, T_P, \allowbreak T_R, T_R, T_R, O)$, losing the boundary between \emph{Alice Smith} and \emph{Bob}.
\emph{Untyped-I BIO} ($N+2 = 4$ tags, $\{O, B_P, B_R, I\}$), which we introduce in this paper, keeps the typed begin tags of BIO but uses one untyped $I$ for every continuation; it outputs $(B_P, I, B_P, \allowbreak B_R, I, I, O)$ and recovers every span, because a left-to-right decoder knows the type of the span that each $I$ continues.
BIO ($2N+1 = 5$ tags) outputs $(B_P, I_P, B_P, \allowbreak B_R, I_R, I_R, O)$, repeating the type on every continuation token; Appendix~\ref{app:gallery} traces all schemes side by side on \eqref{eq:running-example}.

\paragraph{Untyped-I BIO.}
The scheme is not an ad hoc variant of BIO.
It is the construction that attains the lossless floor (Theorem~\ref{thm:min-alphabet}), the unique scheme of that size in which every decoding action has a fixed tag (Proposition~\ref{prop:untyped-i}), and the only one among the four sizes of Table~\ref{tab:roles} whose redundancy vanishes as $N$ grows (Section~\ref{sec:redundancy}).
To our knowledge it has not been proposed as a multi-type tagging scheme; the closest idea is the untyped inside and last tags of \citet{strakova-straka-hajic-2013-new}, which rely on one token of lookahead and use $2N+3$ tags.

\paragraph{Overview.}
After surveying prior schemes (Section~\ref{sec:related}), our analysis rests on one count, the number of flat annotations of a sentence.
Comparing it with the number of tag strings gives the minimum alphabet and shows that this minimum is nearly tight (Section~\ref{sec:bound}).
Section~\ref{sec:ladder} characterizes which left-to-right conventions lead to which tag sets, and Section~\ref{sec:redundancy} uses the same count to compare the redundancy of the larger ones.
The paper is purely theoretical and makes no claims about accuracy.

\section{Tagging Schemes and Prior Work}
\label{sec:related}

Token-level span representations originated in text chunking with IOB1 \citep{ramshaw-marcus-1995-text}, \emph{Start/Join/Other} tagging \citep[Sec.~2.2]{ratnaparkhi-1997-linear}, and the comparison of IOB1, IOB2, IOE1, and IOE2 by \citet{tjong-kim-sang-veenstra-1999-representing}, later popularized by CoNLL-2003 \citep{tjong-kim-sang-de-meulder-2003-introduction}.
\citet{ratinov-roth-2009-design} compared BIO with BILOU across NER benchmarks.
\citet{siefkes-2006-comparison} compared the trivial strategy (our IO), IOB1, IOB2, and BIE, and introduced BIA ($3N+1$ tags), which marks the first token after each span; \citet{konkol-konopik-2015-segment} compared several segment representations for NER.
\citet{strakova-straka-hajic-2013-new} dropped entity types from the inside and last tags of BILOU ($2N+3$ tags), recovering them from the preceding begin tag.
\citet{loper-2007-finding} searched over reversible length-preserving output transformations using held-out accuracy, and \citet{lester-etal-2020-constrained} exploited the transition constraints of BIO and BIOES for efficient constrained decoding.

Our counting, capacity, and redundancy arguments are standard tools of constrained coding and symbolic dynamics \citep{shannon-1948-mathematical,lind-marcus-1995-introduction}; what we add is reading them alongside finite-state characterizations of NER tag alphabets, together with the minimal scheme these characterizations single out.

\section{The Lossless Floor and Capacity}
\label{sec:bound}

\subsection{\texorpdfstring{Exact Minimum Alphabet ($N+1$ vs.\ $N+2$)}{Exact Minimum Alphabet (N+1 vs. N+2)}}
\label{sec:bound-discrete}

Fix a tokenized sentence of length $T \ge 1$ and $N \ge 1$ entity types, writing $\types = \{1, \dots, N\}$.
A \emph{flat NER annotation} is a set of typed spans
\[
  y = \{(\ell_r, u_r, k_r)\}_{r=1}^{m},
\]
where $1 \le \ell_r \le u_r \le T$, $k_r \in \types$, and the intervals $[\ell_r, u_r]$ are pairwise disjoint.
Adjacent spans ($u_r + 1 = \ell_{r+1}$) are allowed, including adjacent spans of the same type ($k_r = k_{r+1}$).
Let $\Y_{N,T}$ be the set of all such annotations over $T$ tokens.

A \emph{lossless one-tag-per-token encoding} over a finite alphabet $\Sigma$ is an injective map $E : \Y_{N,T} \to \Sigma^T$.
We impose \emph{no} structural restriction on $E$ or its inverse: the encoder and decoder need not scan left-to-right and may inspect the entire tag sequence jointly.

\begin{theorem}[Exact minimum lossless alphabet]
\label{thm:min-alphabet}
For every $N \ge 1$, the smallest alphabet $\Sigma$ admitting an injective map $\Y_{N,T} \to \Sigma^T$ has size
\[
  |\Sigma|_{\min} =
  \begin{cases}
    N + 1 & \text{if } T = 1, \\
    N + 2 & \text{if } T \ge 2.
  \end{cases}
\]
\end{theorem}

\begin{proof}
For $T=1$, a single token is either outside or a length-1 span of one of $N$ types, so $|\Y_{N,1}| = N+1$.

Now let $T \ge 2$.
Map each annotation to its \emph{type string} in $\{O, 1, \dots, N\}^T$, which records $O$ or the entity type of each token.
This map is surjective (merge each maximal run of equal types into one span) but not injective: $\{(1,2,1)\}$ and $\{(1,1,1),(2,2,1)\}$ both map to $(1, 1, O, \dots, O)$.
Hence $|\Y_{N,T}| > (N+1)^T$, and by the pigeonhole principle no injective map $\Y_{N,T} \to \Sigma^T$ exists when $|\Sigma| \le N+1$.

Conversely, $N+2$ symbols suffice for all $T \ge 1$ via Untyped-I BIO over $\Sigma = \{O, B_1, \dots, B_N, I\}$: tag each outside token as $O$, and tag each type-$k$ span of width $w \ge 1$ as $B_k I^{w-1}$.
Every $B_k$ opens a new type-$k$ span (even immediately after another type-$k$ span), and every $I$ continues the currently open span.
\end{proof}

The next proposition isolates the source of the one extra symbol beyond the $N+1$ token-level type labels.

\begin{proposition}[Excluding adjacent same-type spans]
\label{prop:no-adjacent}
Let $\Y_{N,T}^{\neq} \subseteq \Y_{N,T}$ exclude annotations with two adjacent spans of the same entity type.
Then $|\Y_{N,T}^{\neq}| = (N+1)^T$ for every $T \ge 1$, and the exact minimum lossless alphabet size drops to $N+1$.
\end{proposition}

\begin{proof}
Restricted to $\Y_{N,T}^{\neq}$, the type-string map from the proof of Theorem~\ref{thm:min-alphabet} is a bijection: every span boundary now coincides with a change of type or an $O$, so merging maximal runs recovers the unique preimage.
\end{proof}

In short, recording each token's entity type takes $N+1$ symbols and determines every span boundary \emph{except} between two adjacent tokens of the same type, where one binary choice remains: \emph{join} them into one span or \emph{cut} between them.
In \eqref{eq:running-example}, four adjacent pairs share a type (\emph{Alice--Smith}, \emph{Smith--Bob}, \emph{New--York}, and \emph{York--Times}), so $2^4 = 16$ annotations share the IO string $(T_P, T_P, T_P, \allowbreak T_R, T_R, T_R, O)$.
The $(N+2)$nd symbol exists to encode these same-type cuts; Section~\ref{sec:bound-info} measures how much information they actually carry.

\subsection{Exact Count and Capacity}
\label{sec:bound-info}

Theorem~\ref{thm:min-alphabet} compares $|\Y_{N,T}|$ with $(N+1)^T$ at each finite $T$.
Comparing growth rates instead gives the \emph{capacity}
\[
  C_N = \lim_{T \to \infty} \frac{1}{T} \log_2 |\Y_{N,T}|,
\]
the least number of bits per token with which any code, not necessarily one tag per token, can distinguish all annotations \citep{shannon-1948-mathematical,lind-marcus-1995-introduction}.
$C_N$ is a property of the annotation set, not of any corpus: real annotations are far from uniform and have much lower entropy.
It is the relevant yardstick here because a tag alphabet must accommodate every annotation.
Write $a_{N,T} = |\Y_{N,T}|$, with $a_{N,0} = 1$ for the empty sentence.

\begin{theorem}[Exact count and recurrence]
\label{thm:enumeration}
For every $N \ge 1$ and $T \ge 0$,
\begin{equation}
  a_{N,T} = \sum_{m=0}^{T} \binom{T+m}{2m} N^m,
  \label{eq:exact-count}
\end{equation}
and, with $a_{N,0} = 1$ and $a_{N,1} = N+1$,
\begin{equation}
  a_{N,T} = (N+2)\,a_{N,T-1} - a_{N,T-2} \quad (T \ge 2).
  \label{eq:recurrence}
\end{equation}
\end{theorem}

\begin{proof}
\emph{Closed form.}
Fix the number of spans $m$.
Their widths $w_1, \dots, w_m \ge 1$ and the $m+1$ outside gaps $g_0, \dots, g_m \ge 0$ satisfy
\[
  \sum_{i=1}^{m} (w_i - 1) + \sum_{i=0}^{m} g_i = T - m.
\]
By stars-and-bars, these $2m+1$ nonnegative integers have $\binom{T+m}{2m}$ solutions; choosing one of $N$ types for each span and summing over $m$ gives \eqref{eq:exact-count}.

\emph{Recurrence.}
Untyped-I BIO establishes a bijection between $\Y_{N,T}$ and length-$T$ strings over $\Sigma = \{O, B_1, \dots, B_N, I\}$ in which $I$ never occurs without an open span (neither at position~1 nor immediately following $O$).
For $T \ge 2$, appending an arbitrary symbol from $\Sigma$ to a valid length-$(T-1)$ string produces $(N+2)\,a_{N,T-1}$ candidate strings whose length-$(T-1)$ prefixes are valid.
A candidate fails global validity if and only if its final two symbols form $(O, I)$, corresponding to appending $I$ to a valid length-$(T-1)$ string terminating in $O$.
Removing that terminal $O$ yields an arbitrary valid length-$(T-2)$ string (the empty string when $T = 2$, and every valid string remains valid when $O$ is appended), accounting for $a_{N,T-2}$ invalid candidates and establishing \eqref{eq:recurrence}.
\end{proof}

\begin{corollary}[Capacity]
\label{cor:capacity}
For every $N \ge 1$,
\[
  C_N = \log_2 \lambda_+, \quad
  \lambda_+ = \frac{N + 2 + \sqrt{N^2 + 4N}}{2},
\]
so $\log_2(N+1) < C_N < \log_2(N+2)$.
More precisely,
\begin{align}
  C_N - \log_2(N{+}1) &= \log_2\!\frac{N{+}3}{N{+}2} + O(N^{-4}), \label{eq:cut-rate}\\[4pt]
  \log_2(N{+}2) - C_N &= \frac{\log_2 e}{(N{+}2)^2} + O(N^{-4}). \label{eq:gap}
\end{align}
\end{corollary}

\begin{proof}
The characteristic polynomial of \eqref{eq:recurrence} is $r^2 - (N+2) r + 1$, with roots
\[
  \lambda_\pm = \frac{N + 2 \pm \sqrt{N^2 + 4N}}{2}.
\]
Since $N^2 < N^2 + 4N < (N+2)^2$ and $\lambda_+ \lambda_- = 1$,
\[
  N+2 > \lambda_+ > N+1 \ge 2 > 1 > \lambda_- = \lambda_+^{-1} > 0.
\]
Solving \eqref{eq:recurrence} with $a_{N,0}=1$ and $a_{N,1}=N+1$ yields
\begin{gather*}
  a_{N,T} = c_+ \lambda_+^T + c_- \lambda_-^T, \\[3pt]
  c_+ = \frac{N + 1 - \lambda_-}{\lambda_+ - \lambda_-} > 0,
\end{gather*}
whence $C_N = \lim_{T \to \infty} \frac{1}{T}\log_2 a_{N,T} = \log_2 \lambda_+$.
Writing $x = N+2$, the identity $\lambda_+ + \lambda_+^{-1} = x$ gives
\[
  \lambda_+ = x - x^{-1} - x^{-3} + O(x^{-5});
\]
since $(x - x^{-1})/(x - 1) = (x + 1)/x$, it follows that
\begin{align*}
  \frac{\lambda_+}{x} &= 1 - x^{-2} + O(x^{-4}), \\[3pt]
  \frac{\lambda_+}{x-1} &= \frac{x+1}{x} + O(x^{-4}),
\end{align*}
whose base-$2$ logarithms give \eqref{eq:gap} and \eqref{eq:cut-rate}.
\end{proof}

\paragraph{Reading the floor and the capacity together.}
Theorem~\ref{thm:min-alphabet} and Corollary~\ref{cor:capacity} are two resolutions of the same count.
Asymptotically, a one-tag-per-token code needs $|\Sigma|^T \ge a_{N,T}$, i.e.\ $|\Sigma| \ge \lambda_+ = 2^{C_N}$; since $|\Sigma|$ is an integer,
\[
  |\Sigma| \ge \lceil \lambda_+ \rceil = \lceil 2^{C_N} \rceil = N+2.
\]
Theorem~\ref{thm:min-alphabet} sharpens this floor from large $T$ to every $T \ge 2$, and the capacity says how tight the rounding is.
Passing from $N+1$ to $N+2$ tags adds $\log_2((N+2)/(N+1))$ bits of room per token, which splits into
\[
  \underbrace{C_N - \log_2(N+1)}_{\text{same-type cuts}} \;+\; \underbrace{\log_2(N+2) - C_N}_{\text{unused}}.
\]
By Proposition~\ref{prop:no-adjacent}, $\log_2(N+1)$ is the capacity without same-type adjacency, so the first term is the information carried by same-type cuts: by \eqref{eq:cut-rate} about $(\log_2 e)/(N+2)$ bits per token, small but nonzero, which is why a whole extra symbol is unavoidable.
By \eqref{eq:gap} the unused part is smaller by a further factor of about $N+2$, so the extra symbol is almost fully used.
For $N=1$, $a_{1,T} = 1, 2, 5, 13, 34, \dots$ are the odd-indexed Fibonacci numbers $F_{2T+1}$ and $\lambda_+ = \varphi^2$; Table~\ref{tab:rates} gives values at the scales of CoNLL-2003 ($N=4$; \citealp{tjong-kim-sang-de-meulder-2003-introduction}), OntoNotes~5.0 ($N=18$; \citealp{pradhan-etal-2013-towards}), and Few-NERD ($N=66$; \citealp{ding-etal-2021-nerd}).

\begin{table}[t]
\centering
\small
\setlength{\tabcolsep}{4.5pt}
\begin{tabular}{@{}rcccc@{}}
\toprule
$N$ & $\lambda_+$ & $C_N$ & Cut info & Unused \\
\midrule
1  & 2.6180  & 1.3885 & 0.3885 & 0.1965 \\
2  & 3.7321  & 1.9000 & 0.3150 & 0.1000 \\
4  & 5.8284  & 2.5431 & 0.2212 & 0.0419 \\
18 & 19.9499 & 4.3183 & 0.0704 & 0.0036 \\
66 & 67.9853 & 6.0872 & 0.0211 & 0.0003 \\
\bottomrule
\end{tabular}
\caption{Capacity $C_N = \log_2\lambda_+$ and its split (bits/token): Cut info $= C_N - \log_2(N{+}1)$ (information carried by same-type cuts) and Unused $= \log_2(N{+}2) - C_N$.}
\label{tab:rates}
\end{table}

\section{What Extra Tags Buy}
\label{sec:ladder}

Section~\ref{sec:bound} showed that $N+2$ tags already represent every flat annotation losslessly.
Larger alphabets appear only when further requirements are imposed.
We formalize left-to-right decoding (Section~\ref{sec:ladder-actions}), derive the scheme that is unique under each of two natural requirements (Sections~\ref{sec:ladder-n2} and~\ref{sec:ladder-iob2}), and place the four sizes in a $2 \times 2$ table (Section~\ref{sec:ladder-roles}).

\subsection{Left-to-Right Decoding Actions}
\label{sec:ladder-actions}

Consider a left-to-right decoder that tracks only the preceding token's entity status:
\[
  s \in \Sset = \{\stateO, 1, \dots, N\},
\]
where $\stateO$ means outside (and is the initial state before token~1) and $k \in \types$ means currently inside a type-$k$ entity.
The legal actions depend on the current state $s$:
\begin{align*}
  \A_{\stateO} &= \{\Outside\} \cup \{\Begin(j) : j \in \types\}, \\
  \A_k &= \A_{\stateO} \cup \{\Continue(k)\} \quad (k \in \types).
\end{align*}
Here $\Outside$ moves to $\stateO$, $\Begin(j)$ starts a new type-$j$ span and moves to $j$, and $\Continue(k)$ extends the open type-$k$ span and stays in $k$.
Every annotation in $\Y_{N,T}$ corresponds bijectively to a valid length-$T$ action sequence from $\stateO$.

A left-to-right encoding assigns a tag $e_s(a) \in \Sigma$ to every legal pair $(s, a)$ with $a \in \A_s$.
For immediate left-to-right decoding, a single condition is necessary and sufficient: \emph{within each state $s$, distinct legal actions receive distinct tags}.
(Otherwise two annotations that agree up to state $s$ and then differ only in the next action produce the same tag prefix; conversely, inverting each row $e_s$ recovers the actions one by one.)
This condition alone leaves a large family of schemes; the schemes studied here, such as Untyped-I BIO, BIO, and IOB1, are picked out by additional conventions about how tags relate across states.
(Right-to-left schemes such as IOE1 and IOE2 \citep{tjong-kim-sang-veenstra-1999-representing} form the mirror-image family.)

\subsection{\texorpdfstring{At $N+2$: Action Consistency Selects Untyped-I BIO}{At N+2: Action Consistency Selects Untyped-I BIO}}
\label{sec:ladder-n2}

The simplest cross-state convention is \emph{action consistency}: every action emits the same tag regardless of the state in which it occurs,
\[
  e_s(a) = e_{s'}(a) \quad \text{whenever } a \in \A_s \cap \A_{s'}.
\]
In particular, each $\Begin(j)$ uses one fixed tag whether it enters type $j$ from outside, from another type, or immediately after another type-$j$ span.

\begin{proposition}[Unique action-consistent minimum]
\label{prop:untyped-i}
Under action consistency, the minimum lossless alphabet size is $N+2$.
At $|\Sigma| = N+2$, the unique scheme up to renaming of tags is \emph{Untyped-I BIO}: one outside tag $O$, one typed start tag $B_k$ per entity type, and one untyped continuation tag $I$.
\end{proposition}

\begin{proof}
In state $\stateO$, the $N+1$ actions $\Outside$, $\Begin(1), \dots, \Begin(N)$ are all legal and must receive $N+1$ distinct tags, say $O, B_1, \dots, B_N$.
By action consistency, these tags are used for the same actions in every entity state $k$.
In state $k$, $\Continue(k)$ is also legal and cannot reuse any of them, so $|\Sigma| \ge N+2$.
At $|\Sigma| = N+2$ only one symbol $I$ remains, forcing $e_k(\Continue(k)) = I$ for every $k$.
\end{proof}

Once begin tags are typed and fixed across states, the minimum alphabet therefore leaves no design choice: Untyped-I BIO is forced.

The same floor is also reached by its IOB1 counterpart, \emph{Untyped-B IOB1}, over $\{O, I_1, \dots, I_N, B\}$: IOB1 \citep{tjong-kim-sang-veenstra-1999-representing,siefkes-2006-comparison} with all $B_k$ merged into one untyped $B$ used only to cut and restart the current type, giving $(I_P, I_P, B, \allowbreak I_R, I_R, I_R, O)$ on \eqref{eq:running-example}.
It is not action-consistent, since $\Begin(k)$ is tagged $I_k$ or $B$ depending on the state.

\subsection{\texorpdfstring{At $2N+1$: Self-Describing Tags Select BIO}{At 2N+1: Self-Describing Tags Select BIO}}
\label{sec:ladder-iob2}

Every scheme above requires the decoder to remember the previous token's entity type in order to interpret an untyped tag.
The opposite convention asks that \emph{the tag at each token, without any prior state, identify the complete typed action}.
Let
\[
  \begin{aligned}
    \U = \{\Outside\} &\cup \{\Begin(j) : j \in \types\} \\
                      &\cup \{\Continue(j) : j \in \types\}
  \end{aligned}
\]
be the set of all $2N+1$ typed actions.

\begin{proposition}[Self-describing tags select BIO]
\label{prop:iob2}
Suppose a left-to-right encoding admits a tag-only decoding map $d : \Sigma \to \U$ with $d(e_s(a)) = a$ for all $s \in \Sset$ and $a \in \A_s$.
Then $|\Sigma| \ge 2N+1$, and at equality the unique encoding up to renaming of tags is \emph{BIO} (IOB2), which assigns distinct tags $O$, $B_k$, and $I_k$ to $\Outside$, $\Begin(k)$, and $\Continue(k)$.
\end{proposition}

\begin{proof}
Every action in $\U$ is legal in some state ($\Outside$ and $\Begin(j)$ in $\stateO$, $\Continue(k)$ in state $k$), so $d$ is surjective and $|\Sigma| \ge 2N+1$.
At equality $d$ is a bijection, forcing $e_s(a) = d^{-1}(a)$ for every state $s$ and legal action $a$.
\end{proof}

BIO is not the only lossless left-to-right scheme of size $2N+1$; IOB1, for instance, uses $B_k$ only for same-type restarts, but its tag $I_k$ means both ``enter $k$'' and ``continue $k$'', so it is not self-describing.
For $N = 1$, $2N+1 = N+2$, and Untyped-I BIO and BIO coincide.
What BIO's extra $N-1$ tags cost in information terms is quantified in Section~\ref{sec:redundancy}.

\subsection{Typed Entry Roles versus Typed Everything}
\label{sec:ladder-roles}

Untyped-I BIO and BIO differ in exactly one respect: whether the continuation tag carries a type.
This suggests a counting rule that also covers the larger schemes.
Let each tag name a boundary \emph{role}, and call a role an \emph{entry role} if it can begin a span.
On an entry token the decoder has no open span from which to inherit a type, so entry roles must be typed; any other role either carries the type or inherits it from the preceding token.
Typing only the entry roles gives
\[
  |\Sigma| = 1 + N \cdot \#\{\text{entry roles}\} + \#\{\text{other roles}\},
\]
while typing every role gives
\[
  |\Sigma| = 1 + N \cdot \#\{\text{roles}\},
\]
the $1$ being $O$.

Without lookahead, the roles are begin ($B$) and inside ($I$), and only $B$ is an entry role: the two rules give $N+2$ (Untyped-I BIO) and $2N+1$ (BIO).
With one token of lookahead, each entity token also records whether the next token continues its span, giving the roles begin-of-multi-token ($B$), inside ($I$), last ($L$/$E$), and unit ($U$/$S$), of which $B$ and $U$ are entry roles: the two rules give $2N+3$ (simplified BILOU; \citealp{strakova-straka-hajic-2013-new}) and $4N+1$ (BIOES/BILOU; \citealp{ratinov-roth-2009-design}).
Table~\ref{tab:roles} shows the resulting $2 \times 2$ arrangement.
The same rule also accounts for BIA \citep{siefkes-2006-comparison}: with all three roles $B$, $I$, and $A$ (after) typed, it has $1 + 3N$ tags.

\begin{table}[t]
\centering
\small
\setlength{\tabcolsep}{4pt}
\begin{tabular}{@{}lcc@{}}
\toprule
 & Entry roles typed & All roles typed \\
\midrule
No lookahead & $N+2$ & $2N+1$ \\
\quad roles $B, I$ & Untyped-I BIO & BIO \\
\addlinespace
1-token lookahead & $2N+3$ & $4N+1$ \\
\quad roles $B, I, L, U$ & Simp.\ BILOU & BIOES \\
\bottomrule
\end{tabular}
\caption{The four lossless sizes as combinations of two choices: whether tags look one token ahead, and whether non-entry roles inherit their type.}
\label{tab:roles}
\end{table}

\section{Redundancy and Legality}
\label{sec:redundancy}

A lossless scheme $E$ maps $\Y_{N,T}$ bijectively onto its set of legal tag strings, so \emph{every lossless scheme has exactly $a_{N,T}$ legal strings}, whatever its alphabet.
The fraction of $\Sigma^T$ that is legal is therefore $a_{N,T}/|\Sigma|^T$, which decays as $2^{-R(E)\,T}$ with
\[
  R(E) = \log_2|\Sigma| - C_N \quad \text{bits per token}.
\]
This makes the schemes of Section~\ref{sec:ladder} directly comparable (Table~\ref{tab:redundancy}).
Untyped-I BIO has $R \to 0$ by \eqref{eq:gap}.
Typing the continuation roles and adding lookahead each cost about one bit per token, and the two costs add: $R \to 1$ for BIO and simplified BILOU and $R \to 2$ for BIOES.
In particular, repeating the type on every continuation token costs about one bit per token, not $\log_2 N$, because it roughly doubles the alphabet.
(Untyped-B IOB1 and IOB1 match Untyped-I BIO and BIO in alphabet size, redundancy, and forbidden-bigram count.)

\begin{table}[t]
\centering
\small
\setlength{\tabcolsep}{2.6pt}
\begin{tabular}{@{}lcccccc@{}}
\toprule
 & & \multicolumn{4}{c}{$R$ (bits/token) at $N =$} & Forbidden \\
\cmidrule(lr){3-6}
Scheme & $|\Sigma|$ & $4$ & $18$ & $66$ & $\infty$ & bigrams \\
\midrule
Untyped-I BIO & $N{+}2$  & 0.042 & 0.004 & 0.000 & $0$ & $0$ \\
BIO          & $2N{+}1$ & 0.627 & 0.891 & 0.968 & $1$ & $1/2$ \\
Simp.\ BILOU & $2N{+}3$ & 0.916 & 0.967 & 0.990 & $1$ & $1/2$ \\
BIOES        & $4N{+}1$ & 1.544 & 1.872 & 1.963 & $2$ & $3/4$ \\
\bottomrule
\end{tabular}
\caption{Per-token redundancy $R = \log_2|\Sigma| - C_N$ (with $\infty$ denoting the $N \to \infty$ limit) and limiting fraction of forbidden tag bigrams.}
\label{tab:redundancy}
\end{table}

\paragraph{Bigram constraints.}
Whenever a scheme leaves some tag strings unused, a linear-chain CRF or constrained Viterbi decoder can forbid particular start tags, tag bigrams, and end tags \citep{lester-etal-2020-constrained}.
Call a scheme \emph{bigram-checkable} if there are sets $\Sigma_{\mathrm{start}}, \Sigma_{\mathrm{end}} \subseteq \Sigma$ and $P \subseteq \Sigma \times \Sigma$ such that a tag string is legal if and only if its first tag lies in $\Sigma_{\mathrm{start}}$, its last tag lies in $\Sigma_{\mathrm{end}}$, and every adjacent pair lies in $P$.

\begin{proposition}[Bigram checkability]
\label{prop:local}
Typed IO, Untyped-I BIO, Untyped-B IOB1, BIO, simplified BILOU, and BIOES are bigram-checkable.
\end{proposition}

\begin{proof}
Typed IO has no illegal strings.
In Untyped-I BIO (resp.\ Untyped-B IOB1), a string is legal iff $I$ (resp.\ $B$) never appears first or right after $O$.
In BIO, a string is legal iff no $I_k$ appears first, after $O$, or after $B_j$ or $I_j$ with $j \ne k$.
In simplified BILOU, $\{O, B_j, U_j\}$ may start a string and follow $\{O, U_k, L\}$, $\{I, L\}$ may follow $\{B_k, I\}$, and $\{O, U_j, L\}$ may end a string; BIOES is the same with $I_k, E_k$ restricted to follow $B_k$ or $I_k$.
\end{proof}

Not every left-to-right scheme is bigram-checkable (Appendix~\ref{app:non-bigram} gives an $N+3$ counterexample).
Redundancy shows up concretely in the fraction of tag bigrams that each scheme forbids (with an initial $I$ also forbidden in Untyped-I BIO):
\begin{align*}
  \text{Untyped-I BIO:} &\quad \frac{1}{(N+2)^2} \to 0, \\[3pt]
  \text{BIO:} &\quad \frac{2N^2 - N}{(2N+1)^2} \to \frac{1}{2}, \\[3pt]
  \text{Simp.\ BILOU:} &\quad \frac{2N^2 + 5N + 5}{(2N+3)^2} \to \frac{1}{2}, \\[3pt]
  \text{BIOES:} &\quad \frac{12N^2}{(4N+1)^2} \to \frac{3}{4}.
\end{align*}
For all four schemes, these limiting fractions coincide with $1 - 2^{-R}$ for the limiting redundancies $R = 0, 1, 1, 2$: their redundancy is spent almost entirely on locally checkable bigram constraints.

\paragraph{Redundancy and error detection.}
In Untyped-I BIO, replacing $B_P$ by $B_R$ at the start of $B_P I^{w-1}$ changes the type of the whole span and yields another legal string; in BIO the same substitution in $B_P I_P^{w-1}$ creates the forbidden bigram $(B_R, I_P)$ whenever $w \ge 2$, which constrained decoding rules out.
A scheme with $R \approx 0$ can detect almost no single-tag errors; this is the price of its compactness.

\section{Discussion and Scope}
\label{sec:discussion}

\paragraph{Structural differences, not accuracy claims.}
All lossless schemes discussed represent the same annotation family $\Y_{N,T}$, and we make no claim about which yields higher accuracy.
Beyond the redundancy and error-detection trade-off of Section~\ref{sec:redundancy}, they differ structurally in two ways.
(i)~\emph{Output and transition size:} Untyped-I BIO collapses the $N$ continuation labels of BIO into one $I$, shrinking the classifier output linearly and the tag-bigram table quadratically, from $(2N+1)^2$ (or $(4N+1)^2$ for BIOES) to $(N+2)^2$.
(ii)~\emph{Frequency of untyped tags:} in Untyped-I BIO the untyped $I$ appears on every non-initial entity token, whereas in Untyped-B IOB1 the untyped $B$ appears only between adjacent same-type spans.
How these differences interact with model architectures, data regimes, and decoding remains an empirical question; the schemes in Appendix~\ref{app:gallery} are natural candidates for such experiments.

\paragraph{Scope and limitations.}
Our analysis covers \emph{flat}, contiguous, singly typed spans, with adjacent same-type spans allowed.
Nested \citep{sohrab-miwa-2018-deep}, overlapping, multi-labeled, or discontinuous \citep{corro-2024-fast} NER define richer annotation families with different counts and alphabet bounds.
Theorem~\ref{thm:min-alphabet} is a worst-case bound over all of $\Y_{N,T}$; corpus-specific restrictions such as disallowing adjacent same-type spans can lower it (Proposition~\ref{prop:no-adjacent}).
Capacity and redundancy are likewise worst-case (uniform) quantities; they describe what an alphabet must accommodate, not how compressible real corpora are.

\bibliography{ref}

\clearpage
\onecolumn
\appendix
\section{A Catalog of Schemes on the Running Example}
\label{app:gallery}

\subsection{Worked Traces and Encoding Rules}
\label{app:traces}

Table~\ref{tab:gallery-overview} traces every scheme discussed on the running annotation \eqref{eq:running-example} with $N = 2$ ($P$ = person, $R$ = organization).
Except for typed IO, every row encodes the same annotation losslessly.

\begin{table}[h!]
\centering
\small
\setlength{\tabcolsep}{6pt}
\begin{tabular}{@{}lcccccccc@{}}
\toprule
Scheme & $|\Sigma|$ ($N{=}2$) & Alice & Smith & Bob & New & York & Times & said \\
\midrule
Typed IO (lossy) & $N{+}1$ ($3$) & $T_P$ & $T_P$ & $T_P$ & $T_R$ & $T_R$ & $T_R$ & $O$ \\
Untyped-I BIO & $N{+}2$ ($4$) & $B_P$ & $I$ & $B_P$ & $B_R$ & $I$ & $I$ & $O$ \\
Untyped-B IOB1 & $N{+}2$ ($4$) & $I_P$ & $I_P$ & $B$ & $I_R$ & $I_R$ & $I_R$ & $O$ \\
Uniform roles & $N{+}3$ ($5$) & $T_P$ & $J$ & $X$ & $T_R$ & $J$ & $J$ & $O$ \\
BIO (IOB2) & $2N{+}1$ ($5$) & $B_P$ & $I_P$ & $B_P$ & $B_R$ & $I_R$ & $I_R$ & $O$ \\
Simplified BILOU & $2N{+}3$ ($7$) & $B_P$ & $L$ & $U_P$ & $B_R$ & $I$ & $L$ & $O$ \\
BIOES / BILOU & $4N{+}1$ ($9$) & $B_P$ & $E_P$ & $S_P$ & $B_R$ & $I_R$ & $E_R$ & $O$ \\
\bottomrule
\end{tabular}
\caption{All schemes traced on $[\text{Alice Smith}]_P\,[\text{Bob}]_P\,[\text{New York Times}]_R$ said. Except for typed IO, which merges \emph{Alice Smith} and \emph{Bob}, every row encodes the same annotation losslessly.}
\label{tab:gallery-overview}
\end{table}

\noindent For a type-$k$ span of width $w \ge 1$ (with outside tokens assigned $O$ throughout), the encoding rules are:
\begin{itemize}
  \item \textbf{Typed IO ($N+1$):} assigns $T_k$ to every token in the span; merging maximal identical runs yields $[\text{Alice Smith Bob}]_P$ and loses the boundary before \emph{Bob}.
  \item \textbf{Untyped-I BIO ($N+2$):} assigns $B_k$ to the initial token and untyped $I$ to the remaining $w-1$ tokens.
  \item \textbf{Untyped-B IOB1 ($N+2$):} assigns $I_k$ to every token, except that a span immediately following another type-$k$ span begins with untyped $B$.
  \item \textbf{Uniform roles ($N+3$):} assigns $T_k$ on initiation after $O$ or $s \ne k$ (and $X$ immediately after another type-$k$ span), followed by $J$ on the remaining $w-1$ tokens (Section~\ref{app:non-bigram}).
  \item \textbf{BIO ($2N+1$):} assigns $B_k$ to the initial token and typed $I_k$ to the remaining $w-1$ tokens.
  \item \textbf{Simplified BILOU ($2N+3$):} assigns $U_k$ when $w=1$; for $w \ge 2$, assigns $B_k$ initially, untyped $I$ on interior tokens, and untyped $L$ on the final token.
  \item \textbf{BIOES ($4N+1$):} assigns $S_k$ when $w=1$; for $w \ge 2$, assigns $B_k$ initially, typed $I_k$ on interior tokens, and typed $E_k$ on the final token.
\end{itemize}

\subsection{\texorpdfstring{A Non-Bigram-Checkable Left-to-Right Scheme at $N+3$}{A Non-Bigram-Checkable Left-to-Right Scheme at N+3}}
\label{app:non-bigram}

Untyped-I BIO lets $B_k$ serve both cross-type entry and same-type restart, while Untyped-B IOB1 lets $I_k$ serve both cross-type entry and continuation.
Separating all three roles with globally uniform tags---$O$ for $\Outside$, $T_j$ for entering type $j$ from any state $s \ne j$, $J$ for $\Continue(k)$, and $X$ for $\Begin(k)$ in state $k$---yields a lossless left-to-right scheme of size $N+3$ whenever $N \ge 2$ (in any state $k \ne j$ the tags $O, T_j, J, X$ are all legal; for $N=1$, $T_1$ may coincide with $X$ or $J$).

\begin{proposition}
\label{prop:uniform-not-bigram}
For $N \ge 2$, the uniform-roles scheme $\{O, T_1, \dots, T_N, J, X\}$ is not bigram-checkable.
\end{proposition}

\begin{proof}
Pick distinct types $p \ne r$.
The string $(T_p, J, T_p)$ is illegal, since cutting and re-entering type $p$ from state $p$ requires $X$.
Yet $T_p$ is a legal first and last tag via $(T_p)$, $(T_p, J)$ occurs in the legal string $(T_p, J, O)$, and $(J, T_p)$ occurs in the legal string $(T_r, J, T_p)$, so no choice of $(\Sigma_{\mathrm{start}}, P, \Sigma_{\mathrm{end}})$ can exclude $(T_p, J, T_p)$ without excluding legal strings.
\end{proof}

\end{document}